\documentclass[conference]{IEEEtran}
\IEEEoverridecommandlockouts
\usepackage[noadjust]{cite}
\usepackage{amsmath,amssymb,amsfonts}
\usepackage{algorithmic}
\usepackage{graphicx}
\usepackage{textcomp}
\usepackage{xcolor}

\usepackage{algorithm}
\usepackage{array}
\usepackage[caption=false]{subfig}

\usepackage{algorithmic}
\usepackage{float}
\usepackage{multirow}
\usepackage{booktabs} 
\usepackage{tabularx}
\usepackage{multirow}
\usepackage{threeparttable}
\usepackage{bbding}
\usepackage{pifont}
\usepackage{wasysym}
\usepackage{amssymb}
\usepackage{makecell}
\usepackage{arydshln}
\usepackage[inline]{enumitem}
\usepackage[colorlinks=true, linkcolor=blue, citecolor=blue, urlcolor=blue]{hyperref}
\usepackage[percent]{overpic}
\usepackage{xcolor}
\usepackage{amsmath, amssymb, amsfonts} 
\usepackage{textcomp}

\def\BibTeX{{\rm B\kern-.05em{\sc i\kern-.025em b}\kern-.08em
    T\kern-.1667em\lower.7ex\hbox{E}\kern-.125emX}}
\begin{document}

\title{
AgriTATSR: Agricultural Task-Aware Thermal Super-Resolution for Crop Water Stress Assessment 
}

\author{
\IEEEauthorblockN{Phan NguyenPhu\textsuperscript{1$\dagger$}, Minh TranQuang\textsuperscript{1$\dagger$}, Sang NguyenQuang\textsuperscript{2}, Dang BuiDinh\textsuperscript{3*}}

\IEEEauthorblockA{\textsuperscript{1}\textit{Hanoi - Amsterdam High School for the Gifted, Hanoi, Vietnam}}
\IEEEauthorblockA{\textsuperscript{2}\textit{Department of Computer Science, National Yang Ming Chiao Tung University, Hsinchu, Taiwan}}
\IEEEauthorblockA{\textsuperscript{3}\textit{VNU University of Engineering and Technology, Hanoi, Vietnam}}
\IEEEauthorblockA{
\textsuperscript{$\dagger$}\textit{Equal Contribution,} \textsuperscript{*}\textit{Corresponding author: dangdinh@vnu.edu.vn}}
}


\maketitle

\begin{abstract}
Reliable crop water stress assessment requires physiologically meaningful thermal imagery, yet low-cost UAV-mounted sensors often produce low-resolution thermal observations that limit accurate Crop Water Stress Index (CWSI) estimation. To address this issue, we propose AgriTATSR, an RGB-guided task-aware thermal image super-resolution framework for agricultural water stress monitoring. AgriTATSR consists of an Attentive Structural Guidance Stream (ASGS), which extracts hierarchical high-frequency structural priors from high-resolution RGB images, and a Selective Physiological Gating Stream (SPGS), which progressively integrates these priors through Efficient Spatial Processing Groups (ESPGs). By combining multi-scale feature extraction, spatial gating, and efficient channel attention, ESPG selectively enhances physiologically meaningful thermal structures while preserving computational efficiency. Under multi-objective supervision, AgriTATSR jointly optimizes reconstruction fidelity and downstream CWSI-based drought classification performance. Experiments on a multi-species greenhouse dataset show that the proposed method achieves an F1-score of 84.03\%, while maintaining competitive reconstruction quality and edge-deployment efficiency on an NVIDIA Jetson Nano 4GB.
\end{abstract}

\section{Introduction}
\label{sec:introduction}

Overcoming the resolution limits of thermal imaging is paramount to unlocking the full potential of large-scale precision agriculture and ensuring accurate diagnosis of crop water stress. The Crop Water Stress Index (CWSI) has become a standard metric for quantifying this stress by normalizing canopy temperature to environmental conditions \cite{idso1981canopy, belfiore2019infrared}. Although aerial thermal remote sensing facilitates broad crop monitoring \cite{water_stress_sweet_potato_2024}, its practical application suffers from a critical resolution-diagnostic gap. Since affordable UAV-mounted thermal sensors yield low-resolution data, fine-grained leaf thermal signals inevitably become indistinguishable from the surrounding soil background.

Quality-enhancement methods \cite{sgnet,fdsr, rsag, suft, dctnet, e2dsr, esrpcb, surveyvqe_atc2025, mdfi, ovqe_vvc,mfqe_vvc}, especially Guided Super-Resolution (GSR)~\cite{fdsr, rsag, sgnet, e2dsr, esrpcb, suft, dctnet}, can help alleviate these limitations by exploiting high-resolution RGB guidance to reconstruct thermal images. However, most existing methods \cite{fdsr, rsag, sgnet, e2dsr, esrpcb} are primarily designed and evaluated on indoor depth datasets \cite{nyudepth, fdsr}, where optimization focuses on reconstruction fidelity rather than downstream crop water stress assessment.

\begin{figure}[!t]
    \centering
    \includegraphics[width=\linewidth]{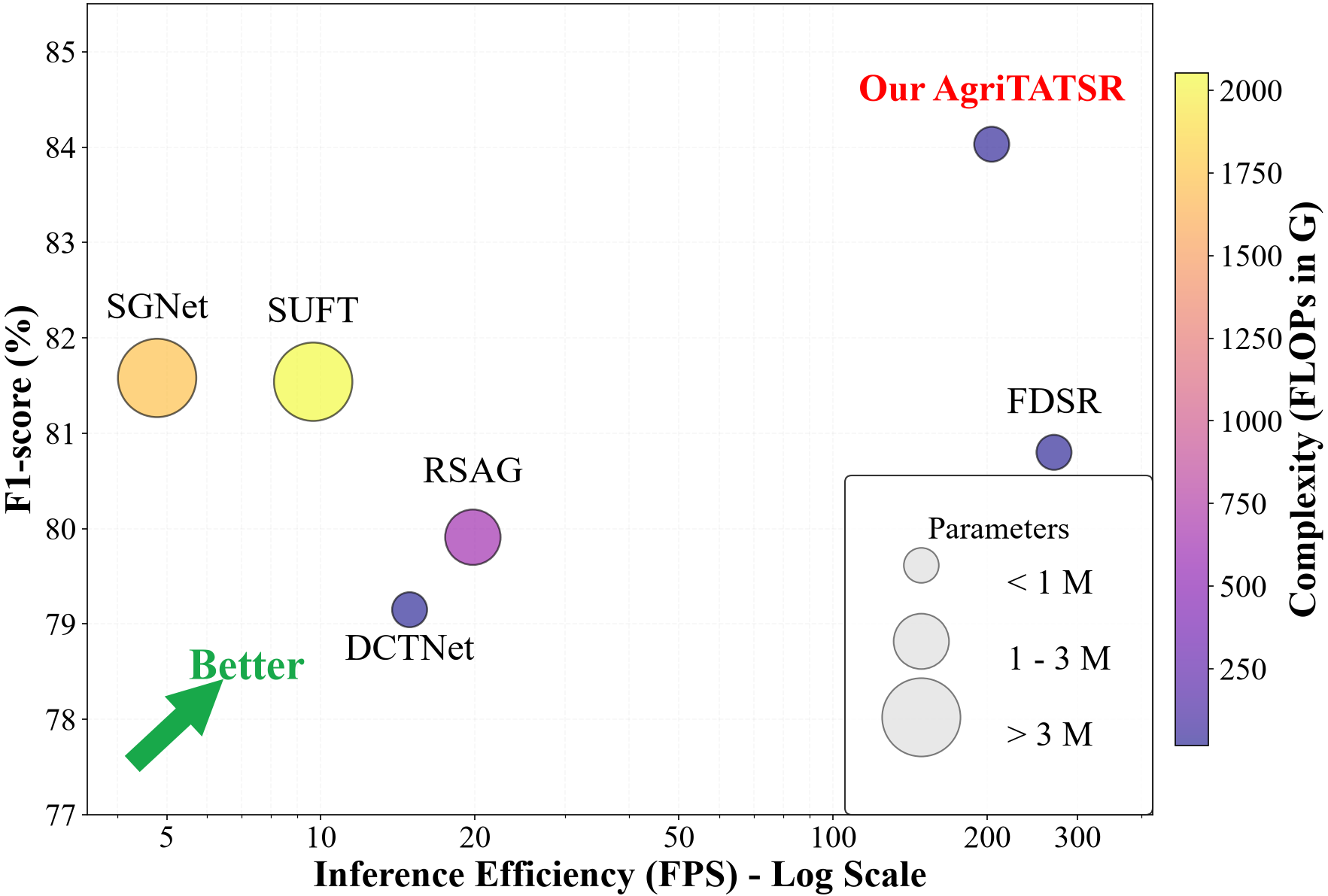}
    
    \vspace{0pt} 
    \caption{Performance and efficiency trade-off of the proposed model compared to state-of-the-art methods on NVIDIA RTX 4080.}
    \label{fig:tradeoff}
    \vspace{-1cm} 
\end{figure}
\begin{figure*}[!t]
    \centering
    \includegraphics[width=\linewidth]{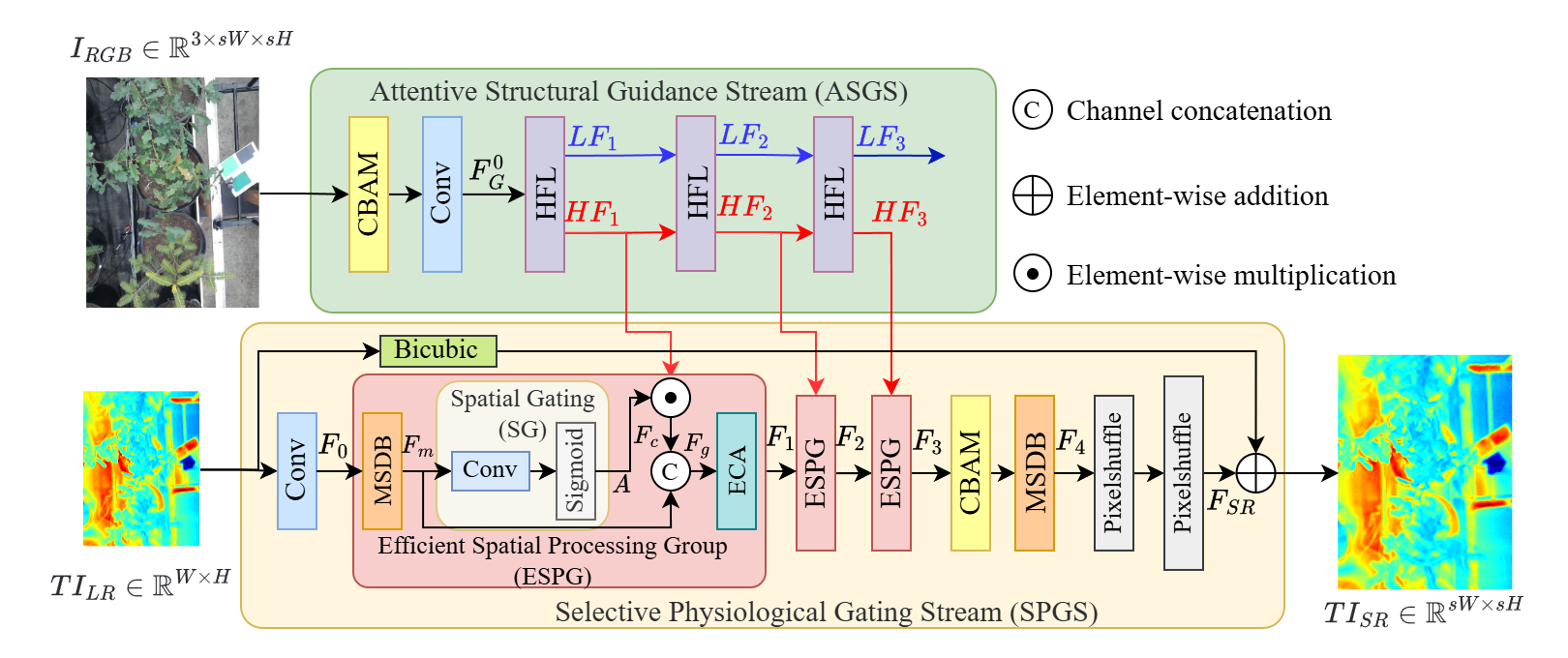}
    \caption{Overall architecture of the proposed AgriTATSR framework.}
    \label{fig:proposed_model}
    \vspace{-0.5cm }
\end{figure*}

Furthermore, agricultural thermal imaging is complicated by environmental variability, including sun--shade transitions and irradiance fluctuations, which reduce the robustness of thermal measurements and hinder canopy isolation \cite{app14135623}. Consequently, improving reconstruction quality alone is insufficient for reliable CWSI estimation, yet existing methods rarely integrate thermal super-resolution and CWSI-based assessment into a unified optimization framework.

To address these challenges, we propose AgriTATSR, a unified dual-stream architecture specifically optimized to bridge the gap between thermal reconstruction fidelity and robust physiological diagnosis. The main contributions are:
\begin{itemize}
\item We propose AgriTATSR, a dual-stream architecture with hierarchical RGB guidance for preserving diagnostic thermal information.
\item We introduce an Efficient Spatial Processing Group (ESPG) for lightweight spatial and channel-wise feature refinement.
\item We employ a multi-objective optimization strategy for jointly improving reconstruction fidelity and CWSI-based physiological consistency.
\item We demonstrate the effectiveness of AgriTATSR through extensive experiments and real-time deployment on an NVIDIA Jetson Nano 4GB.
\end{itemize}

\section{Related Works}
\label{sec:related}
\subsection{Guided Super-Resolution}
\label{sec:GSR}

Guided Super-Resolution reconstructs high-resolution (HR) target maps using structural cues from aligned HR RGB images. Methods such as SGNet \cite{sgnet}, FDSR \cite{fdsr}, RSAG \cite{rsag}, and DCTNet \cite{dctnet} improve boundary preservation and high-frequency detail reconstruction. However, they mainly optimize pixel-level reconstruction fidelity (e.g., RMSE and PSNR), which may not preserve physiologically meaningful information for agricultural thermal imaging. Existing agricultural SR studies (e.g., Yamamoto et al. \cite{s17112557}) focus on RGB imagery, leaving task-aware thermal SR largely unexplored.

\subsection{Drought Monitoring and the Role of CWSI}
\label{sec: motivation}
Thermal imaging enables non-invasive drought monitoring by capturing canopy temperature variations associated with plant transpiration \cite{app14135623}. While RGB--thermal approaches exploit complementary information, they remain sensitive to environmental variations and limited thermal resolution \cite{FEVGAS2025100881,sandhya2025thermal}. CWSI provides a normalized physiological representation that reduces these effects \cite{belfiore2019infrared}. However, CWSI is typically treated as a post-processing step rather than being integrated into an end-to-end framework, motivating a task-aware framework for drought classification.
\section{Proposed Method}
\label{sec:proposed_method}

\subsection{System Overview}
\label{ssec:system_overview}


Our proposed AgriTATSR consists of two complementary branches: the \textit{Attentive Structural Guidance Stream} (ASGS) and the \textit{Selective Physiological Gating Stream} (SPGS), as presented in Fig.~\ref{fig:proposed_model}. Given an HR RGB image $I_{RGB} \in \mathbb{R}^{3 \times sW \times sH}$, where $s$ is the scale factor, the ASGS first extracts multi-level structural representations and progressively generates three intermediate high-frequency guidance features, denoted as ${HF}_1$, ${HF}_2$, and ${HF}_3$--which preserve critical structural details and edge information from the visible modality to effectively guide the thermal image reconstruction. Complementing this visible-modality stream, the SPGS processes the low-resolution (LR) thermal image $TI_{LR}\in \mathbb{R}^{W \times H}$ for primary reconstruction. By progressively injecting the extracted high-frequency guidance features into the SPGS, the network selectively refines thermal features and recovers physiologically meaningful structures, ultimately outputting the HR thermal image  $TI_{SR}\in \mathbb{R}^{sW \times sH}$.


\subsection{Attentive Structural Guidance Stream (ASGS)}

The upper branch of Fig.~\ref{fig:proposed_model} details the ASGS, which processes the HR RGB image $I_{RGB}$ to extract hierarchical structural guidance. Built upon the guidance branch of FDSR~\cite{fdsr}, this stream uses an initial Convolutional Block Attention Module (CBAM)~\cite{cbam} to amplify informative structural responses. This attention mechanism enables the subsequent convolutional layer ($Conv$) and High-Frequency Layers (HFLs) to generate highly discriminative guidance features.

In the initial stage, a CBAM block and a subsequent convolutional layer sequentially refine the high-resolution RGB input $I_{RGB}$ to generate the first guidance feature map $F_G^0:$

\begin{equation}
F_G^0 = Conv(CBAM(I_{RGB})).
\end{equation}
Subsequently, three cascaded HFLs adopted from FDSR~\cite{fdsr} progressively process the projected feature. Each HFL simultaneously extracts a low-frequency $LF_i$ and a high-frequency $HF_i$ feature, passing both to the next HFL for hierarchical extraction: 
\begin{align}
LF_1, HF_1 &= HFL_1(F_G^0),\\
LF_i, HF_i &= HFL_2(LF_{i-1}, HF_{i-1}), \quad \text{for } i \in \{2, 3\}.
\end{align}

It can be noted that these high-frequency features $HF_{1-3}$ preserve critical structural and texture information that typically degrades during super-resolution. In the next stage, we inject them into SPGS to progressively enhance the recovery of high-frequency details in the reconstructed thermal image.

\begin{figure}[!t]
    \centering
    \includegraphics[width=\linewidth]{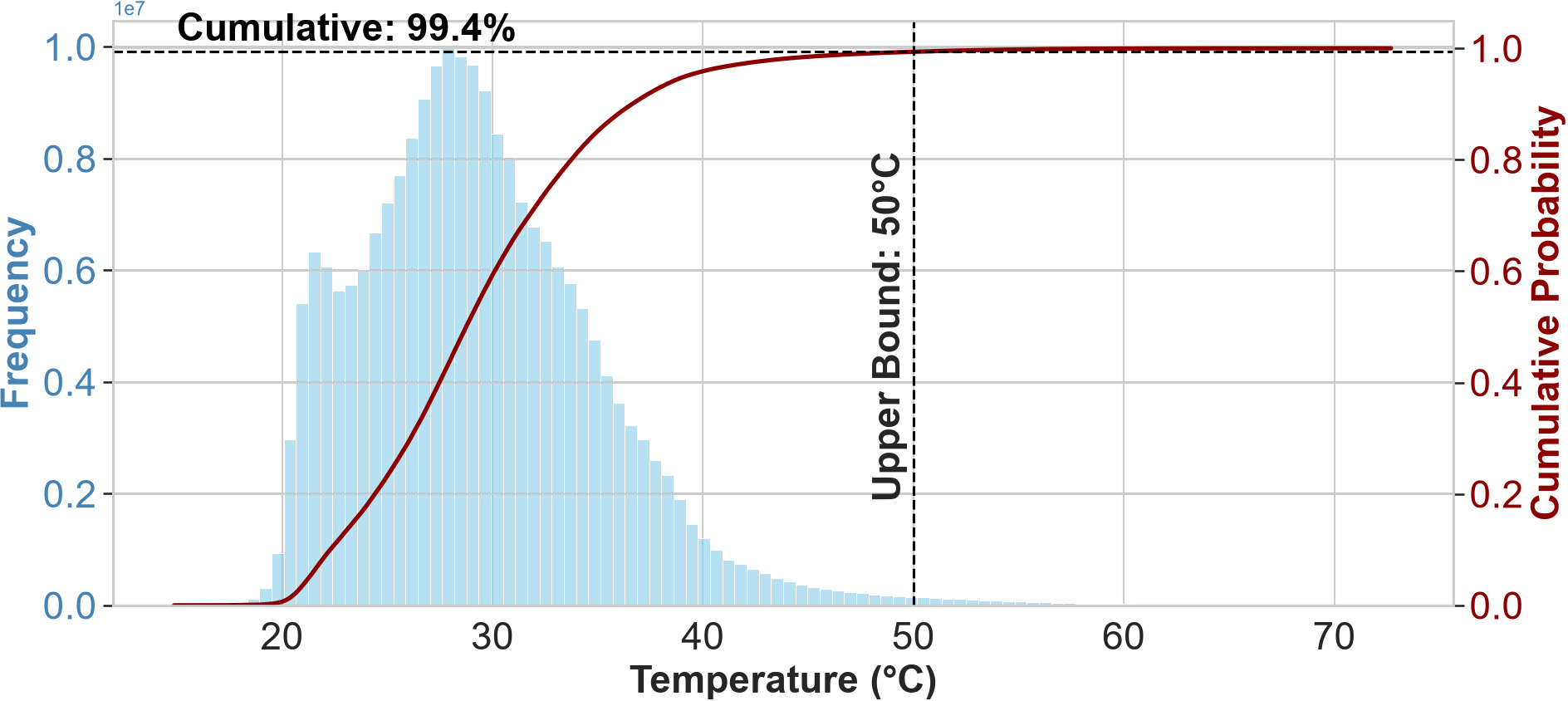}
    
    \caption{Temperature distribution and cumulative distribution function (CDF) of the dataset.}
    \label{fig:cdfdataset}
    \vspace{-0.3cm} 
\end{figure}
\subsection{Selective Physiological Gating Stream (SPGS)}







As depicted in the lower part of           Fig.~\ref{fig:proposed_model}, the SPGS serves as the main thermal reconstruction branch of AgriTATSR. It progressively transforms the LR thermal image $TI_{LR} \in \mathbb{R}^{W \times H}$ into the corresponding HR thermal image $TI_{SR}\in \mathbb{R}^{sW \times sH}$ by selectively incorporating the hierarchical guidance features produced by the ASGS. To achieve this goal, the stream organizes its reconstruction process into three consecutive ESPGs, followed by feature refinement and residual reconstruction.

Initially, a convolutional layer projects the LR thermal image $TI_{LR}$ into feature space $F_0$, which is then refined by three cascaded ESPGs guided by ASGS high-frequency features:
\begin{align}
F_0 &=Conv(TI_{LR}),\\
F_{i} &= ESPG_{i}(F_{i-1},HF_{i}), \quad \text{for } i \in \{1, 2, 3\},
\end{align}
where $F_{1-3}$ represent the intermediate output features of the corresponding ESPG module. High-frequency features $HF_1$, $HF_2$, and $HF_3$ help the ESPGs transfer relevant RGB details while suppressing cross-modal noise. This progressive guidance improves the recovery of fine boundaries, textures, and physiological thermal patterns.

After the three ESPGs, we use an additional CBAM to emphasize informative channel and spatial responses. The subsequent Multi-Scale Dilated Block (MSDB), adopted from FDSR~\cite{fdsr}, further aggregates contextual information across multiple receptive fields:
\begin{align}
F_4 &= MSDB(CBAM(F_3)),
\end{align}

Finally, the reconstruction head upsamples the refined feature map, and a global residual connection adds the bicubic-upsampled thermal input to obtain the SR thermal image $TI_{SR}$:
\begin{align}
F_{SR} &= Up(F_4),\\
TI_{SR} &= F_{SR}+Bicubic(TI_{LR}, s),
\end{align}
where $Up(\cdot)$ denotes two successive PixelShuffle layers. This residual formulation preserves the low-frequency content of $TI_{LR}$ and guides the network toward recovering missing high-frequency details. In Section~\ref{subsec:espg}, we describe the proposed ESPG in detail.

\begin{table}[!t]
    \caption{Summary of the Greenhouse Experimental Dataset Distribution Across Four Tree Species.}
    \label{tab:dataset_stats}
    \centering
    \begin{tabular}{lccc}
        \toprule
        Species & Healthy Samples & Drought Samples & Total Samples \\
        \midrule
        Oak              & 80                       & 78                       & 158                    \\
        Silver fir       & 90                       & 87                       & 177                    \\
        Douglas fir      & 88                       & 90                       & 178                    \\
        Beech            & 99                       & 97                       & 196                    \\ 
        \midrule
        Total   & 357             & 352             & 709           \\ 
        \bottomrule
    \end{tabular}
    \vspace{-0.5cm}
\end{table}

\begin{table*}[!th]
\caption{Detailed F1-score comparison across four tree species for various models.}
\label{tab:species_f1_comparison}
\centering
\small
\begin{tabular}{lcccccccc}
\toprule
Species & GT & Bicubic & SGNet \cite{sgnet} & FDSR \cite{fdsr} & RSAG \cite{rsag} & SUFT \cite{suft} & DCTNet \cite{dctnet} & AgriTATSR \\
\midrule
Oak
& \textcolor{red}{85.00}
& 75.32
& \textcolor{blue}{81.68}
& \textcolor{red}{85.00}
& \textcolor{blue}{81.68}
& \textcolor{red}{85.00}
& 75.32
& \textcolor{red}{85.00} \\

Silver fir
& \textcolor{blue}{77.49}
& 77.37
& \textcolor{blue}{77.49}
& 75.00
& 75.00
& 75.00
& 77.37
& \textcolor{red}{80.00} \\

Douglas fir
& \textcolor{blue}{76.67}
& 68.62
& \textcolor{blue}{76.67}
& \textcolor{blue}{76.67}
& 72.62
& \textcolor{blue}{76.67}
& 72.61
& \textcolor{red}{80.83} \\

Beech
& \textcolor{red}{88.31}
& \textcolor{red}{88.31}
& \textcolor{red}{88.31}
& \textcolor{red}{88.31}
& \textcolor{red}{88.31}
& \textcolor{red}{88.31}
& \textcolor{red}{88.31}
& \textcolor{red}{88.31} \\
\midrule
Average
& \textcolor{blue}{82.40}
& 78.33
& 81.58
& 81.54
& 79.91
& 81.54
& 79.15
& \textcolor{red}{84.03} \\
\bottomrule
\end{tabular}
\vspace{-0.5cm}
\end{table*}

\subsection{Efficient Spatial Processing Group (ESPG)}
\label{subsec:espg}

To address weak textures and blurred boundaries that obscure physiological features in thermal images, we introduce the ESPG as the core SPGS reconstruction module. It combines multi-receptive-field contextual extraction, spatial gating, and efficient channel attention to selectively enhance these features with low computational overhead.

Given the intermediate reconstruction feature $F_{i-1}$ and its corresponding hierarchical guidance feature $HF_i$, the ESPG employs the MSDB module~\cite{fdsr} to capture multi-receptive-field context and subsequently integrates it into a unified feature representation $F_m$:
\begin{equation}
F_m = MSDB(F_{i-1}).
\end{equation}
Afterward, the Spatial Gating (SG) module transforms the fused contextual feature $F_m$ into a spatial attention map:
\begin{equation}
A = SG(F_m) = Sigmoid(Conv(F_m)).
\end{equation}
The attention map $A$ then gates the corresponding hierarchical guidance feature $HF_i$, emphasizing informative structural regions and suppressing irrelevant responses:
\begin{equation}
F_g=A\odot HF_{i},
\end{equation}
where $\odot$ denotes element-wise multiplication.

To enrich the thermal context with complementary structural details, the ESPG concatenates the filtered guidance feature $F_g$ with the fused contextual thermal representation $F_m$. Subsequently, an Efficient Channel Attention (ECA) module~\cite{eca} adaptively recalibrates this concatenated feature to produce the final output representation:
\begin{equation}
F_i=ECA(F_c)=ECA(Concat(F_g,F_{m})).
\end{equation}

By capturing local cross-channel interactions through a lightweight one-dimensional convolution without dimensionality reduction, the ECA module enables the ESPG to effectively exploit complementary thermal and structural information while maintaining computational efficiency.

\subsection{Implementation Details}

\subsubsection{Physiological Thermal Representation} \label{phy representation}

To preserve physiological information, we establish an upper temperature bound of $50^\circ$C--encompassing over $99.4\%$ of observations (Fig.~\ref{fig:cdfdataset})--and subsequently normalize the physical temperatures ($T$, $^\circ$C) to $TI \in [0,1]$:
\begin{equation}
TI = \mathrm{clip}\left(\frac{T-10}{40}, 0, 1\right).
\end{equation}

Within SAM2-extracted canopy regions \cite{sam2}, the Crop Water Stress Index (CWSI) estimation function $\mathcal{C}(.)$ is computed from the thermal input $TI$ as:
\begin{equation}
\mathcal{C}(TI) = \mathrm{clip}\left(
\frac{(TI \cdot 40 + 10)-T_{\mathrm{wet}}}
{T_{\mathrm{dry}}-T_{\mathrm{wet}}+\epsilon},
0,1
\right),
\end{equation}
where $T_{\mathrm{wet}}$ and $T_{\mathrm{dry}}$ denote the wet and dry reference temperatures, respectively, and $\epsilon=10^{-8}$ is a stability constant.

\subsubsection{Training Objective} \label{ref: training objective}
We train AgriTATSR using a multi-objective loss that jointly promotes reconstruction fidelity, physiological consistency, and semantic discriminability:
\begin{equation}
\mathcal{L}_{total} = \lambda_1\mathcal{L}_{SPA} + \lambda_2\mathcal{L}_{CWSI} + \lambda_3\mathcal{L}_{DIST} + \lambda_4\mathcal{L}_{SPG},
\end{equation}
where $\lambda_{1-4}$ denote the loss weights.

Spatial reconstruction loss ($\mathcal{L}_{SPA}$) enforces pixel-level fidelity using the Smooth-$L_1$ operator:
\begin{equation}
\mathcal{L}_{SPA} = \frac{1}{N} \sum_{p \in P} \operatorname{Smooth-}L_1 (TI_{SR,p} - TI_{GT,p}),
\end{equation}
where $P$ denotes the set of all spatial coordinates (pixel positions) in the image grid, $p = (x, y)$ represents an individual pixel location within that domain, and $N$ is the number of pixels in set $P$. 

To preserve physiological consistency, CWSI loss ($\mathcal{L}_{CWSI}$) is computed within canopy mask $M$:
\begin{equation}
\mathcal{L}_{CWSI} = \frac{1}{\sum M} \sum_{p\in P} \left| \left( \mathcal{C}(TI_{SR,p}) - \mathcal{C}(TI_{GT,p}) \right) M_p \right|.
\end{equation}

Dual-level semantic distillation~\cite{distillation} ($\mathcal{L}_{DIST}$) aligns feature and logit representations via a pre-trained ResNet-18 teacher network $\mathcal{T}$:
\begin{align}
\mathcal{L}_{DIST} &= \mathcal{L}_{FEAT} + \mathcal{L}_{LOGIT},\\
\mathcal{L}_{FEAT} &= \left\|\phi_{\mathcal{T}}\left(\mathcal{C}(TI_{SR})\right)-\phi_{\mathcal{T}}\left(\mathcal{C}(TI_{GT})\right)\right\|_2^2,\\
\mathcal{L}_{LOGIT} &= \tau^2\,\mathrm{KL}\left[\sigma(z_t/\tau)\|\sigma(z_s/\tau)\right],
\end{align}
where $\phi_{\mathcal{T}}$ denotes intermediate features, $z_{t,s}$ are logits, $\tau$ is the distillation temperature, $\sigma(.)$ denotes the Softmax function, and $\mathrm{KL}$ denotes the Kullback-Leibler divergence, which measures the discrepancy between the teacher and student probability distributions.

Finally, selective physiological gating loss ($\mathcal{L}_{SPG}$) regularizes intermediate gating maps $\mathcal{G}_i$ using multi-scale CWSI targets:
\begin{equation}
\mathcal{L}_{SPG}=\frac{1}{N_g}\sum_{i=1}^{N_g}\left\|\mathcal{G}_i-\psi_i\left(\mathcal{C}(TI_{GT})\right)\right\|_1,
\end{equation}
where $N_g$ is the number of ESPGs and $\psi_i$ is a scale-specific downsampling operator.
\begin{figure*}[!t]
    \captionsetup[subfloat]{labelformat=empty, justification=centering,
    singlelinecheck=false}
    \begin{center}
        \newcommand{\rowArg}{1.6cm}
        \newcommand{\fullheight}{4.5cm}
        \newcommand{\fullwidth}{5.85cm}
        \newcommand{\patchwidth}{2.4cm}
        \newcommand{\patchheight}{1.8cm}
        \setlength\tabcolsep{0.1cm}
        \scriptsize
        
        \begin{tabular}[b]{c c c c c}

            \multirow{2}{*}[\rowArg]{
                \subfloat[Thermal SR map -- T45]
                {\includegraphics[width=\fullwidth, height=\fullheight]
                    {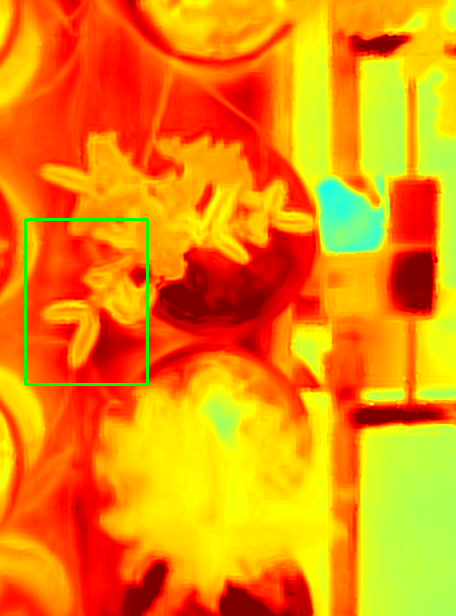}}} &

            \subfloat[GT\protect\linebreak]
            {\includegraphics[width=\patchwidth, height=\patchheight]
                {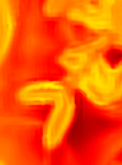}} &
            \subfloat[Bicubic\protect\linebreak]
            {\includegraphics[width=\patchwidth, height=\patchheight]
                {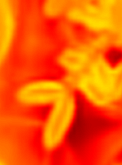}} &
            \subfloat[SGNet\protect\linebreak]
            {\includegraphics[width=\patchwidth, height=\patchheight]
                {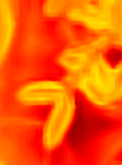}} &
            \subfloat[FDSR\protect\linebreak]
            {\includegraphics[width=\patchwidth, height=\patchheight]
                {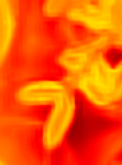}} \\[-0.2cm]&

            \subfloat[RSAG\protect\linebreak]
            {\includegraphics[width=\patchwidth, height=\patchheight]
                {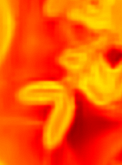}} &
            \subfloat[SUFT\protect\linebreak]
            {\includegraphics[width=\patchwidth, height=\patchheight]
                {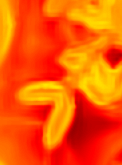}} &
            \subfloat[DCTNet\protect\linebreak]
            {\includegraphics[width=\patchwidth, height=\patchheight]
                {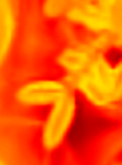}} &
            \subfloat[AgriTATSR (Ours)\protect\linebreak]
            {\includegraphics[width=\patchwidth, height=\patchheight]
                {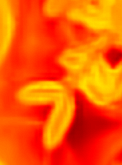}} \\ [-0.35cm]

            \multirow{2}{*}[\rowArg]{
                \subfloat[CWSI map -- T45]
                {\includegraphics[width=\fullwidth, height=\fullheight]
                    {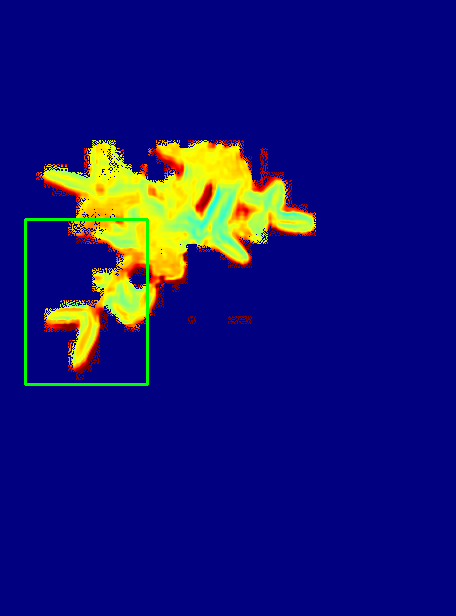}}} &

            \subfloat[GT\protect\linebreak(RMSE/Class/Conf)]
            {\includegraphics[width=\patchwidth, height=\patchheight]
                {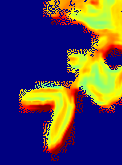}} &
            \subfloat[Bicubic\protect\linebreak(0.015/H/52.46\%)]
            {\includegraphics[width=\patchwidth, height=\patchheight]
                {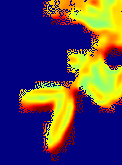}} &
            \subfloat[SGNet\protect\linebreak(0.007/H/50.80\%)]
            {\includegraphics[width=\patchwidth, height=\patchheight]
                {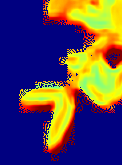}} &
            \subfloat[FDSR\protect\linebreak(0.007/H/50.50\%)]
            {\includegraphics[width=\patchwidth, height=\patchheight]
                {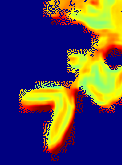}} \\ [-0.2cm] &

            \subfloat[RSAG\protect\linebreak(0.008/H/52.11\%)]
            {\includegraphics[width=\patchwidth, height=\patchheight]
                {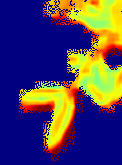}} &
            \subfloat[SUFT\protect\linebreak(0.006/H/50.80\%)]
            {\includegraphics[width=\patchwidth, height=\patchheight]
                {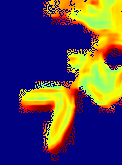}} &
            \subfloat[DCTNet\protect\linebreak(0.013/H/52.29\%)]
            {\includegraphics[width=\patchwidth, height=\patchheight]
                {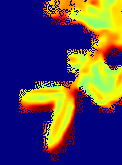}} &
            \subfloat[AgriTATSR (Ours)\protect\linebreak(0.008/\textcolor{red}{\textbf{D}}/51.62\%)]
            {\includegraphics[width=\patchwidth, height=\patchheight]
                {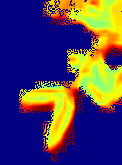}} \\

        \end{tabular}
    \end{center}
    \setlength{\abovecaptionskip}{0pt plus 2pt minus 2pt}
		\setlength{\belowcaptionskip}{0pt plus 2pt minus 2pt}
    \caption{Visual comparison of super-resolved thermal maps and CWSI maps for Silver Fir (T45). AgriTATSR correctly identifies the drought status (\textbf{D}) by preserving fine-grained physiological signals compared to Healthy (\textbf{H}) predictions by other methods.}
    \label{fig:qualitative_results}
    \vspace{-0.5cm}
\end{figure*}

\section{Experiments} \label{sec:evaluation}
\subsection{Experiment Settings} \label{ssec:implementation}
\subsubsection{Datasets}
We train and evaluate AgriTATSR on a multimodal greenhouse dataset~\cite{dataset} containing 709 samples from 80 tree saplings across four species (Table~\ref{tab:dataset_stats}). Following the evaluation split of the Judge Network (Fold 2), we split the data at the tree level to create 64 training tree IDs and 16 unseen validation tree IDs. Next, calibrated 16-bit thermal images ($640\times480$) are aligned with RGB guidance and normalized to $TI\in[0,1]$, with LR inputs generated by $\times4$ bicubic downsampling. All samples include SAM2 canopy masks~\cite{sam2} and wet/dry reference points. Finally, a 5-fold ResNet-18~\cite{resnet} provides both the Teacher (Fold 4) and an independent Judge (Fold 2).

\subsubsection{Training Details}
We implemented AgriTATSR in PyTorch and trained it for 300 epochs on an RTX 4080 using Automatic Mixed Precision, a batch size of 1, and synchronized horizontal flipping. We optimized with Adam (initial learning rate $5\times10^{-5}$, halved every 100 epochs) and set loss weights to $\{\lambda_1, \lambda_2, \lambda_3, \lambda_4\} = \{1.0, 0.5, 0.1, 0.02\}$. To maximize diagnostic utility, we selected the final model based on the validation F1-score of an independent ResNet-18 Judge Network rather than standard reconstruction loss.

\subsubsection{Evaluation Methodologies}
We evaluate performance using reconstruction fidelity (PSNR, SSIM), physiological consistency (CWSI-RMSE), diagnostic utility (F1-score), and efficiency (FLOPs, FPS). Reconstructed thermal maps are converted to CWSI maps and evaluated by a frozen ResNet-18 Judge Network, with F1-score as the primary metric. We conduct our efficiency measurements on an NVIDIA RTX 4080 and a Jetson Nano 4GB (FP16 ONNX), and highlight the best and second-best results in \textcolor{red}{red} and \textcolor{blue}{blue}.

\subsection{Experimental Results} \label{ssec:experiment}

\begin{table}[!t]
\caption{Complexity comparison of different models on NVIDIA RTX 4080 (R) and Jetson Nano (N) platforms.}
\label{tab:hardware_comprehensive}
\centering
\small
\setlength{\tabcolsep}{6pt}
\renewcommand{\arraystretch}{1.15}

\resizebox{\linewidth}{!}{
\begin{tabular}{l c c cc c}
\toprule
\multirow{2}{*}{Model}        & \multirow{2}{*}{Params (M) $\downarrow$} & \multirow{2}{*}{FLOPs (G) $\downarrow$} & \multicolumn{2}{c}{FPS $\uparrow$} & \multirow{2}{*}{F1-score (\%) $\uparrow$} \\
\cmidrule{4-5}
                               &                                          &                                          & R                          & N                         &                                          \\
\midrule
SGNet \cite{sgnet}             & 4.05                                     & 1728.2                                   & 4.79                       & --                        & \textcolor{blue}{81.58}                 \\
FDSR \cite{fdsr}               & \textcolor{blue}{0.60}                   & \textcolor{blue}{27.15}                  & \textcolor{red}{269.8}     & \textcolor{red}{4.56}     & 81.54                                    \\
RSAG \cite{rsag}               & 2.33                                     & 636.27                                   & 19.80                      & 0.20                      & 79.91                                    \\
SUFT \cite{suft}               & 5.51                                     & 2051.8                                   & 9.66                       & --                        & 81.54                                    \\
DCTNet \cite{dctnet}           & \textcolor{red}{0.04}                    & \textcolor{red}{17.54}                   & 14.90                      & 0.31                      & 79.15                                    \\
AgriTATSR                      & 0.78                                     & 34.20                                    & \textcolor{blue}{203.9}    & \textcolor{blue}{3.61}    & \textcolor{red}{84.03}                  \\
\bottomrule
\end{tabular}%
}
\begin{flushleft}
\scriptsize{\textit{Note:} (--) indicates system crash due to memory overflow or operator incompatibility.}
\end{flushleft}
\vspace{-0.7cm}
\end{table}

\subsubsection{Quantitative Comparison with State-of-the-Art Methods}
\label{quant comparison with sota}

We compare our AgriTATSR with SGNet \cite{sgnet}, FDSR \cite{fdsr}, RSAG \cite{rsag}, SUFT \cite{suft}, and DCTNet \cite{dctnet}. For a fair comparison, all competing models are retrained on the new dataset, and their species-wise F1-scores are reported in Table~\ref{tab:species_f1_comparison}. It can be seen that, AgriTATSR achieves the highest average F1-score (84.03\%), outperforming the classifier using ground-truth (GT) inputs (82.40\%). This suggests that task-aware optimization learns feature representations that are more discriminative for downstream drought classification than those obtained directly from the raw thermal observations.

Across all species, we observe that AgriTATSR maintains consistently strong performance. While the model achieves results comparable to the GT baseline for Oak and Beech—indicating stability under relatively separable conditions—we note much more pronounced improvements for the two fir species due to their higher intra-canopy variability and finer spatial structures. Specifically, AgriTATSR achieves F1-scores of 80.00\% for Silver fir and 80.83\% for Douglas fir, exceeding the performance of both the GT-based classifier and all competing SR methods. Ultimately, this demonstrates that the proposed framework thrives in challenging cases where spatially ambiguous thermal signals and fine-grained physiological details are critical for accurate drought discrimination.



\subsubsection{Qualitative Comparison with State-of-the-Art methods} Fig.~\ref{fig:qualitative_results} visualizes the super-resolved thermal maps (top) and the corresponding CWSI maps (bottom) for Silver Fir (T45) across all compared methods. While all baseline methods yield visually plausible reconstructions, they consistently misclassify the sample as \textit{Healthy}. AgriTATSR, conversely, accurately predicts \textit{Drought}. Interestingly, AgriTATSR does not achieve the lowest CWSI-RMSE for this sample, emphasizing a critical finding: minimizing reconstruction error does not automatically maximize diagnostic utility. Instead, incorporating task-aware supervision is essential for learning representations that effectively drive downstream drought classification.


\subsubsection{Efficiency Analysis} \label{efficiency analysis}

Table~\ref{tab:hardware_comprehensive} and Fig.~\ref{fig:tradeoff} compare computational efficiency under a fixed LR thermal input of $160\times120$ ($\times4$ bicubic downsampling from $640\times480$), with RGB guidance retained at $640\times480$. AgriTATSR achieves the highest F1-score (84.03\%) with only 34.20G FLOPs and 0.78M parameters.

On the NVIDIA RTX 4080, AgriTATSR runs at 203.98 FPS, approximately $40\times$ faster than SGNet. On the Jetson Nano, it maintains 3.61 FPS with FP16 ONNX acceleration, while SGNet and SUFT exceed the 4GB memory limit. Although FDSR is slightly faster (4.56 FPS), it delivers lower diagnostic accuracy. AgriTATSR requires only 413.8 MB of peak memory, demonstrating an effective trade-off between diagnostic performance and edge deployment efficiency. 

\begin{table}[!t]
\centering
\caption{Ablation Study of the ESPG Module Components.}
\label{tab:ablation_espg}
\renewcommand{\arraystretch}{1.2}
\setlength{\tabcolsep}{6pt}

\resizebox{\columnwidth}{!}{
\begin{tabular}{ccccccc}
\toprule

\multicolumn{3}{c}{ESPG Components} &
\multirow{2}{*}{CWSI RMSE $\downarrow$} &
\multirow{2}{*}{PSNR $\uparrow$} &
\multirow{2}{*}{SSIM $\uparrow$} &
\multirow{2}{*}{F1-score $\uparrow$} \\

\cmidrule{1-3}

MSDB &
Spatial Gating &
ECA
& & & & \\

\midrule

$\checkmark$ & &
&
0.0110
&
52.27
&
0.9958
&
\textcolor{blue}{83.22} \\

$\checkmark$
&
$\checkmark$
&
&
\textcolor{red}{0.0100}
&
\textcolor{blue}{53.42}
&
\textcolor{red}{0.9967}
&
\textcolor{blue}{83.22} \\

$\checkmark$
&
$\checkmark$
&
$\checkmark$
&
\textcolor{blue}{0.0101}
&
\textcolor{red}{53.45}
&
\textcolor{red}{0.9967}
&
\textcolor{red}{84.03} \\

\bottomrule
\end{tabular}
}
\vspace{-0.5cm}
\end{table}
\subsection{Ablation Study} \label{sec:ablation_study}
We conduct a systematic ablation study to evaluate the contribution of each component within the proposed ESPG module, as reported in Table \ref{tab:ablation_espg}. Initially, using only the MSDB module yields an 83.22\% F1-score, 52.27 dB PSNR, and 0.0110 CWSI RMSE, indicating its limited ability to suppress background interference in complex agricultural scenes. To address this, we introduce a Spatial Gating mechanism to explicitly highlight relevant canopy structures. While this addition significantly improves reconstruction fidelity (i.e., increasing PSNR to 53.42 dB and dropping RMSE to 0.0100), the diagnostic F1-score remains unchanged. To resolve this, we further incorporate ECA. This final integration yields optimal performance, raising the F1-score to 84.03\% without sacrificing reconstruction quality (53.45 dB PSNR, 0.0101 RMSE), thereby validating the complementary design of spatial and channel modeling.
\section{Conclusions}
This paper presents AgriTATSR, a task-aware thermal super-resolution framework for crop water stress assessment. By integrating structural guidance, physiological gating, and multi-objective supervision, it improves downstream drought classification while maintaining competitive reconstruction quality. Experiments on a greenhouse RGB--thermal dataset demonstrate an average F1-score of 84.03\% together with efficient inference on both desktop and edge platforms. These results demonstrate the potential of AgriTATSR for low-cost precision agriculture. Future work will extend the framework to larger field-scale datasets under diverse outdoor conditions.

\label{sec:conclusions}

\bibliographystyle{IEEEtran}
\bibliography{IEEEabrv, paper}

@inproceedings{fdsr,
  title={Towards Fast and Accurate Real-World Depth Super-Resolution: Benchmark Dataset and Baseline},
  author={He et al., Lingzhi},
  booktitle={IEEE/CVF CVPR},
  pages={9229--9238},
  year={2021}
}

@inproceedings{sgnet,
  title={SGNet: Structure Guided Network via Gradient-Frequency Awareness for Depth Map Super-Resolution},
  author={Wang, Zhengxue and Yan, Zhiqiang and Yang, Jian},
  booktitle={Proceedings of the AAAI Conference on Artificial Intelligence},
  volume={38},
  number={6},
  pages={5823--5831},
  year={2024}
}

@inproceedings{dctnet,
  title={Discrete Cosine Transform Network for Guided Depth Map Super-Resolution},
  author={Zhao, Zixiang and Zhang, Jiangshe and Xu, Shuang and Lin, Zudi and Pfister, Hanspeter},
  booktitle={Proceedings of the IEEE/CVF Conference on Computer Vision and Pattern Recognition (CVPR)},
  pages={5697--5707},
  year={2022}
}

@inproceedings{rsag,
  title={Recurrent Structure Attention Guidance for Depth Super-Resolution},
  author={Yuan et al., Jiayi},
  booktitle={IEEE CVPR},
  pages={1113--1122},
  year={2023}
}

@inproceedings{suft,
  title={Symmetric Uncertainty-Aware Feature Transmission for Depth Super-Resolution},
  author={Shi, Wuxuan and Ye, Mang and Du, Bo},
  booktitle={Proceedings of the 30th ACM International Conference on Multimedia (ACM MM)},
  pages={3867--3876},
  year={2022}
}

@inproceedings{resnet,
  title={Deep Residual Learning for Image Recognition},
  author={He, Kaiming and Zhang, Xiangyu and Ren, Shaoqing and Sun, Jian},
  booktitle={Proceedings of the IEEE Conference on Computer Vision and Pattern Recognition (CVPR)},
  pages={770--778},
  year={2016}
}

@article{dataset,
  title={Capturing early signs of drought stress in tree saplings with a low-cost thermal camera to support irrigation monitoring in drought-prone reforestation sites},
  author={Hahn et al., Leonie A.},
  journal={Ecological Informatics},
  volume={96},
  pages={103814},
  year={2026}
}

@article{belfiore2019infrared,
  title={Infrared Thermography to Estimate Vine Water Status: Optimizing Canopy Measurements and Thermal Indices for the Varieties Merlot and Moscato in Northern Italy},
  author={Belfiore, Nicola and Vinti, Rosanna and Lovat, Lorenzo and Chitarra, Walter and Tomasi, Diego and de Bei, Roberta and Meggio, Franco and Gaiotti, Federica},
  journal={Agronomy},
  volume={9},
  number={12},
  pages={821},
  year={2019}
}

@article{idso1981canopy,
  title = {Canopy Temperature as a Crop Water Stress Indicator},
  author = {Idso, S. B. and Jackson, R. D. and Pinter Jr, P. J. and Reginato, R. J. and Hatfield, J. L.},
  journal = {Water Resources Research},
  volume = {17},
  number = {4},
  pages = {1133--1138},
  year = {1981},
}

@inproceedings{cbam,
  title={CBAM: Convolutional Block Attention Module},
  author={Woo, Sanghyun and Park, Jongchan and Lee, Joon-Young and Kweon, In So},
  booktitle={Proceedings of the European Conference on Computer Vision (ECCV)},
  pages={3--19},
  year={2018}
}

@inproceedings{eca,
    author = {Wang, Qilong and Wu, Banggu and Zhu, Pency and Li, Peihua and Zuo, Wangmeng and Hu, Qinghua},
    title = {ECA-Net: Efficient Channel Attention for Deep Convolutional Neural Networks},
    booktitle = {Proceedings of the IEEE/CVF Conference on Computer Vision and Pattern Recognition (CVPR)},
    month = {June},
    year = {2020}
}

@article{FEVGAS2025100881,
    title = {Integrating thermal infrared and RGB imaging for early detection of water stress in lettuces with comparative analysis of IoT sensors},
    journal = {Smart Agricultural Technology},
    volume = {11},
    pages = {100881},
    year = {2025},
    author = {Georgios Fevgas et al.}
}

@article{app14135623,
    author = {Rajwade et al., Yogesh A.},
    title = {Thermal–RGB Imagery and Computer Vision for Water Stress Identification of Okra (Abelmoschus esculentus L.)},
    journal = {Applied Sciences},
    volume = {14},
    year = {2024},
    number = {13},
    aritcle-number = {5623}
}

@article{sandhya2025thermal,
  title={Thermal and RGB image dataset for detection and management of Fall Army Worm (FAW) infestation in maize},
  author={Sandhya, P. and Venkataramana, B. and Kumar, T. P. and Sujatha, R.},
  journal={Frontiers in Agronomy},
  volume={7},
  pages={1629681},
  year={2025}
}

@article{water_stress_sweet_potato_2024,
  title     = {Water stress level classification of sweet potato using infrared thermal imaging and plant growth indicators},
  author    = {Choi Ji Won and others},
  journal   = {Korean Journal of Agricultural Science},
  volume    = {51},
  number    = {4},
  pages     = {753--766},
  year      = {2024},
}

@article{s17112557,
author = {Yamamoto, Kyosuke and Togami, Takashi and Yamaguchi, Norio},
title = {Super-Resolution of Plant Disease Images for the Acceleration of Image-based Phenotyping and Vigor Diagnosis in Agriculture},
journal = {Sensors},
volume = {17},
year = {2017},
}

@misc{distillation,
  doi = {10.48550/ARXIV.1503.02531},
  author = {Hinton,  Geoffrey and Vinyals,  Oriol and Dean,  Jeff},
  title = {Distilling the Knowledge in a Neural Network},
  publisher = {arXiv},
  year = {2015},
  copyright = {arXiv.org perpetual,  non-exclusive license}
}

@misc{sam2,
  doi = {10.48550/ARXIV.2408.00714},
  author = {Ravi et al.,  Nikhila},
  title = {SAM 2: Segment Anything in Images and Videos},
  publisher = {arXiv},
  year = {2024},
  copyright = {arXiv.org perpetual,  non-exclusive license}
}

@misc{nyudepth,
      title={Indoor Semantic Segmentation using depth information}, 
      author={Camille Couprie and Clément Farabet and Laurent Najman and Yann LeCun},
      year={2013},
      eprint={1301.3572},
      archivePrefix={arXiv},
      primaryClass={cs.CV},
}

@article{esrpcb,
title = {ESRPCB: An edge guided super-Resolution model and ensemble learning for tiny Printed Circuit Board defect detection},
journal = {Engineering Applications of Artificial Intelligence},
volume = {159},
pages = {111547},
year = {2025},
issn = {0952-1976},
doi = {https://doi.org/10.1016/j.engappai.2025.111547},
author = {Xiem HoangVan and Dang Bui Dinh and Thanh Nguyen Canh and Van-Truong Nguyen},}

@inproceedings{surveyvqe_atc2025,
  title={Compressed Video Quality Enhancement: Classifying and Benchmarking over Standards},
  author={HoangVan, Xiem and BuiDinh, Dang and NguyenQuang, Sang and Peng, Wen-Hsiao},
    booktitle = {Proc. Int. Conf. Adv. Technol. Commun. (ATC)},
  pages={1--6},
  year={2025},
}

@inproceedings{ovqe_vvc,
  title={Enhancing quality for vvc compressed videos with omniscient quality enhancement model},
  author={HoangVan, Xiem and Minh, Hieu Bui and NguyenQuang, Sang and Peng, Wen-Hsiao},
  booktitle = {Proc. Int. Conf. Adv. Technol. Commun. (ATC)},
  pages={544--549},
  year={2024},
  organization={IEEE}
}

@inproceedings{mfqe_vvc,
  title={Enhancing quality for vvc compressed videos with multi-frame quality enhancement model},
  author={HoangVan, Xiem and Nguyen, Huu-Hung},
  booktitle = {Proc. Int. Conf. Adv. Technol. Commun. (ATC)},
  pages={172--176},
  year={2020}
}

@article{e2dsr,
  title={E2DSR: Edge-Enhanced Representation for Deep Super-Resolution in Machine Vision Applications},
  author={HoangVan, Xiem and Hai, Long Luong and Canh, Thanh Nguyen},
  journal={REV Journal on Electronics and Communications},
  volume={15},
  number={4},
  year={2026}
}

@article{mdfi,
  author={NguyenQuang, Sang and Minh, Hieu Bui and BuiDinh, Dang and HoangVan, Xiem},
  journal={IEEE Transactions on Consumer Electronics}, 
  title={{MDFI}: A Multi-Domain Features Integration for Compressed Video Quality Enhancement}, 
  year={2026},
  volume={},
  number={},
  pages={1-1},
  doi={10.1109/TCE.2026.3725873}}

\end{document}